\documentclass[runningheads]{llncs}

\usepackage[T1]{fontenc}
\usepackage{lmodern}
\usepackage{graphicx}
\usepackage{amsmath,amssymb}
\usepackage{booktabs}
\usepackage{xcolor}
\usepackage{url}
\usepackage[expansion=false]{microtype}
\usepackage{placeins}

\graphicspath{{fig/}}

\begin{document}

\title{SurgAnon: Out-of-Body Detection in Robotic Surgical Video via Gated Multi-Prompt Text Fusion with Temporal Modeling}
\titlerunning{SurgAnon: OoB Detection via Gated Multi-Prompt Text Fusion}

\author{Suyash Kumar$^{1,2\star\dagger}$ \and
Sébastien Frey$^{1,3\star}$ \and
Ezem Sura Ekmekci\inst{1} \and
Duccio Lalli\inst{1,5,6} \and
Quentin Rudondy\inst{3} \and
Pierre Berthet-rayne\inst{4} \and
Herve Delingette\inst{1} \and
Fran\c{c}ois Bremond\inst{1} \and
Nicholas Ayache\inst{1}}

\authorrunning{Kumar and Frey et al.}

\institute{
Universit\'e C\^ote d'Azur, Inria, Sophia-Antipolis, France \and
Indian Institute of Technology (BHU) Varanasi, India \and
CHU Nice, Nice, France \and
Carvolix, Nice, France \and
EURECOM, Sophia Antipolis, France \and
Politecnico di Torino, Turin, Italy \\
\email{kumar.suyash2304@gmail.com (corresponding author), frey.s@chu-nice.fr}}

\maketitle

\let\thefootnote\relax
\footnotetext{$^\star$ Equal contribution.}
\addtocounter{footnote}{-1}
\footnotetext{$^\dagger$ Corresponding author.}
\addtocounter{footnote}{-1}

\begin{abstract}
\sloppy
Out-of-body (OoB) detection identifies frames in which the laparoscopic camera exits the patient. It is a prerequisite for privacy-preserving surgical video anonymisation and downstream AI tasks, yet no standardized evaluation protocol exists for the robotic domain under annotation scarcity. We address this gap with three contributions. First, a \textbf{lightweight timestamp annotation protocol} requiring only 15--20~minutes per video, enabling institutions to annotate robotic procedures without per-frame clinical review. Second, a \textbf{controlled comparative evaluation} of 17 da~Vinci robotic procedures across 12 procedure types ($\approx$\,24h\,26\, min; 5 training, 12 test), on which OoBNet, IODA (zero-shot and supervised), and four ablated variants are all evaluated under \emph{identical} training conditions. Third, \textbf{GatedTextFusion-LSTM}, a strong baseline that fuses SurgVLP visual embeddings with dynamically gated class-specific text prompts and models the sequence with a stateful LSTM, achieving F1$_\text{smooth}$\,=\,\textbf{0.9849} and AP\,=\,\textbf{0.9956} on the held-out test set, outperforming OoBNet supervised (F1$_\text{smooth}$\,=\,0.9390, AP\,=\,0.9572) and IODA supervised (F1$_\text{smooth}$\,=\,0.9663, AP\,=\,0.9883) with 24\% fewer parameters compared to IODA. Notably, our model yields only 1 missed (false negative) OoB segment across the 12 test videos, and this residual error occurs at an IB$\leftrightarrow$OoB transition frame rather than mid-segment inside an out-of-body scene. A semi-supervised extension via LSTM self-training on 15 pseudo-labelled videos further improves AP to 0.9964, demonstrating that the evaluation protocol enables label-efficient research. On the gynaecological procedure, the model achieves perfect segment-level accuracy (zero FP/FN), addressing the heightened privacy sensitivity of such cases for women's health surgery.
\end{abstract}


\section{Introduction}
Robotic minimally invasive surgery produces long endoscopic recordings that routinely contain out-of-body (OoB) segments. Detecting and excising these segments is a prerequisite for privacy-compliant data sharing and for downstream surgical AI tasks including phase recognition and skill assessment.
Despite growing interest in OoB detection~\cite{lavanchy2023,schulze2023,debacker2024}, existing methods were each developed and evaluated under different data regimes: OoBNet~\cite{lavanchy2023} was validated across multiple laparoscopic GI centres, while IODA~\cite{schulze2023} was trained on 100 laparoscopic procedures across 23 procedure types, requiring dense manual annotation by a medical expert across the full dataset. Critically, purely visual methods struggle with ambiguous frames like electrocautery smoke, blurry trocar transitions, and warm-toned exterior skin textures that share low-level statistics with intra-abdominal tissue, none of which can be resolved without semantic understanding of the surgical scene. Neither provides an annotation protocol suited to institutions that can realistically label only a handful of robotic videos, and neither has been validated specifically on da~Vinci robotic surgery under annotation scarcity.
In this work, we propose a new anonymisation evaluation protocol and detection method to address this gap. Using a segment-level \textbf{timestamp annotation protocol} requiring only 15--20~minutes per video, we annotate 17 da~Vinci robotic procedures spanning 12 clinically diverse procedure types, establishing a \textbf{controlled comparison} where all methods train on the \emph{same} 5 labelled videos and evaluate on the same 12 held-out procedures. Our method yields only 1 missed OoB segment across the 12 test videos, and this residual error occurs at an IB$\leftrightarrow$OoB transition frame rather than mid-segment inside an out-of-body scene.

\paragraph{Our contributions.}
{\sloppy
\textbf{(1) Timestamp annotation protocol and controlled evaluation:} a lightweight 15--20~min per-video labelling approach enabling 17 da~Vinci procedures across 12 types to be annotated, with all methods trained and evaluated under identical conditions.
\textbf{(2) GatedTextFusion-LSTM:} a strong baseline achieving F1$_\text{smooth}$\,=\,0.9849 and AP\,=\,0.9956, outperforming OoBNet (F1$_\text{smooth}$\,=\,0.9390, AP\,=\,0.9572) and IODA supervised (F1$_\text{smooth}$\,=\,0.9663, AP\,=\,0.9883), while using 24\% fewer parameters than IODA and yielding only 1 missed OoB segment (false negative) across the 12 test videos, located at a transition frame rather than within an out-of-body scene.
\textbf{(3) Semi-supervised extension:} LSTM self-training on 15 pseudo-labelled videos further improves AP to 0.9964, requiring no additional human annotation.
\par}

\section{Related Work}
\paragraph{Out-of-body detection.}
OoBNet~\cite{lavanchy2023} uses MobileNetV2 with a stateful LSTM, validated across multiple laparoscopic centres. IODA~\cite{schulze2023} employs AlexNet with a stateless LSTM, trained on 100 laparoscopic videos across 23 procedure types. ROBAN~\cite{debacker2024} targets real-time live-streaming robotic surgery. Zohar et al.~\cite{zohar2020} apply semi-supervised re-annotation, Wang et al.~\cite{wang2023} use self-supervised pre-training with minimal labels, and Leon~Barbed et al.~\cite{leonbarbed2026} use unsupervised descriptors for endoscopy segmentation. None exploit surgical language supervision.
\paragraph{Vision-language models and prompt engineering.}
SurgVLP~\cite{yuan2025} pre-trains a joint image-text encoder on surgical video, producing 768-dimensional embeddings where similar surgical concepts are geometrically close. CLIP~\cite{radford2021} showed that a single text query can guide zero-shot classification; CoOp~\cite{zhou2022} and ProDA~\cite{lu2022} learn prompt representations from data. Our approach instead maintains a fixed interpretable prompt bank with per-frame soft selection, preserving human readability.

\section{Method}

\subsection{Problem Formulation}

\begin{figure}[!htb]
\centering
\includegraphics[width=0.75\textwidth]{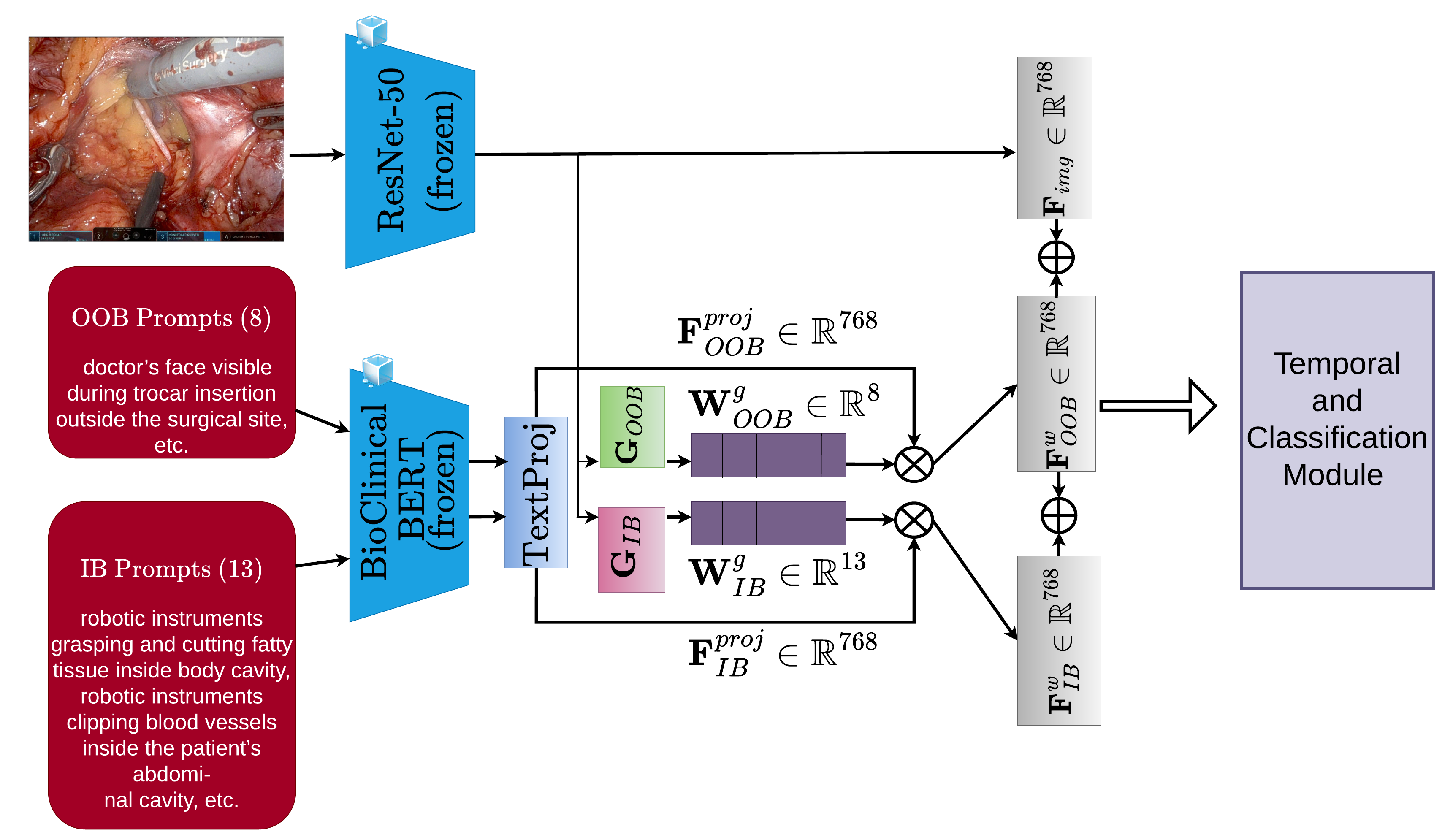}

\smallskip
\small{(a) Gated Multi-Prompt Text Fusion}
\smallskip

\includegraphics[width=0.75\textwidth]{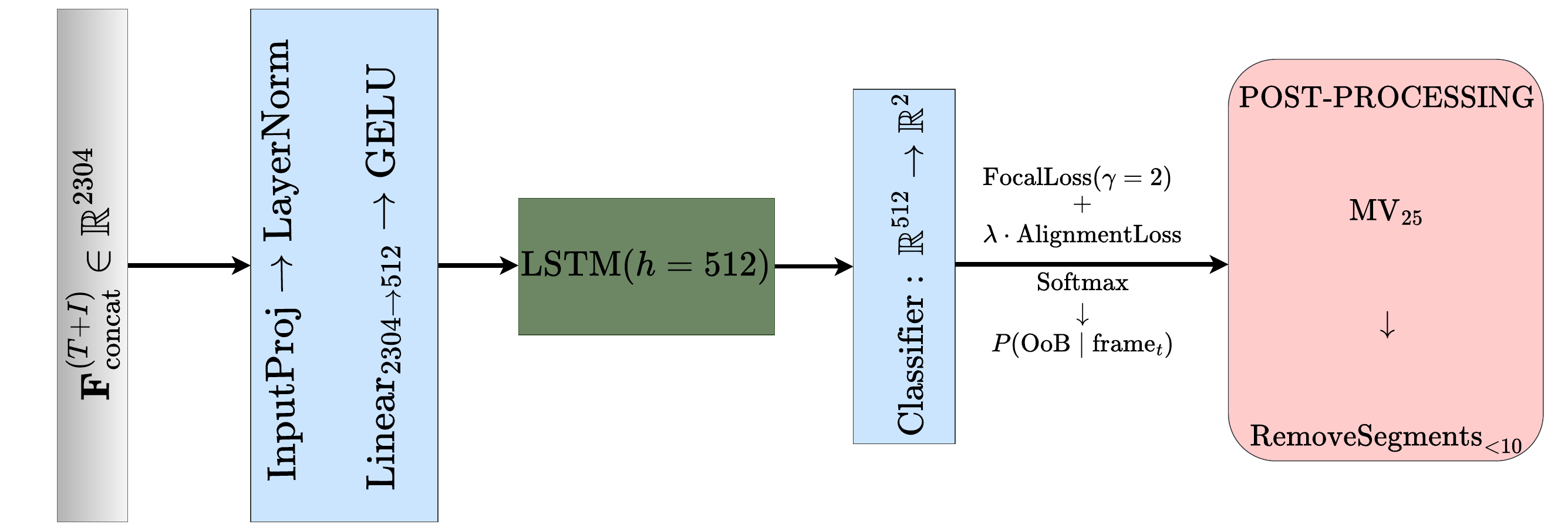}

\smallskip
\small{(b) Temporal and Classification Module}
\caption{Overview of \textbf{GatedTextFusion-LSTM}. \textbf{(a)} A frame is encoded by a frozen ResNet-50 backbone into $\mathbf{F}_\text{img} \in \mathbb{R}^{768}$. A bank of 13~IB and 8~OoB text prompts is projected via TextProj; gate networks $\mathbf{G}_\text{IB}$, $\mathbf{G}_\text{OoB}$ produce soft attention weights, yielding $\mathbf{F}^\text{w}_\text{IB}, \mathbf{F}^\text{w}_\text{OoB} \in \mathbb{R}^{768}$ concatenated into $\mathbf{F}^{(T+I)}_\text{concat} \in \mathbb{R}^{2304}$. \textbf{(b)} The representation passes through LayerNorm $\to$ Linear$_{2304\to512}$ $\to$ GELU, a 2-layer stateful LSTM ($h\!=\!512$), and a linear classifier. Post-processing: sliding majority vote (window~25) and short-segment suppression ($<$10~frames).}
\label{fig:arch}
\end{figure}

Given a robotic surgical video $\{x_t\}_{t=1}^{T}$, the goal is to predict a binary label $y_t \in \{0,1\}$ per frame ($y_t=1$ indicates OoB). Each frame is encoded by a frozen SurgVLP ResNet-50 backbone(layer 4 unfrozen in the case of GatedTextFusion MLP): $\mathbf{F}_{\text{img},t} = \text{SurgVLP}_\text{vision}(x_t) \in \mathbb{R}^{768}$. We process videos in non-overlapping windows of $L=64$ frames, carrying the LSTM hidden state across windows. Fig.~\ref{fig:arch} gives an overview.

\subsection{Multi-Prompt Text Bank}

We define a curated bank of $K_\text{IB}=13$ in-body and $K_\text{OB}=8$ out-of-body prompts describing instrument-tissue interactions and extra-corporeal scenes, respectively, encoded once offline and L2-normalised. Table~\ref{tab:prompts} shows representative examples.

\begin{table}[h!]
\caption{Representative prompt examples (2 of 13 IB; 2 of 8 OoB).}
\label{tab:prompts}
\centering
\resizebox{\textwidth}{!}{%
\begin{tabular}{@{}ll@{}}
\toprule
Class & Example prompt \\
\midrule
In-body & Robotic instruments grasping and cutting fatty tissue inside body cavity \\
In-body & Placing surgical mesh inside the abdominal wall during hernia repair \\
\midrule
Out-of-body & Doctor's face visible during trocar insertion outside the surgical site \\
Out-of-body & Camera outside the patient showing the operating room environment \\
\bottomrule
\end{tabular}%
}
\end{table}

\subsection{Gated Text Fusion}

A shared trainable projection $\mathbf{W}_\text{proj} \in \mathbb{R}^{768 \times 768}$ maps frozen text embeddings into the visual feature space: $\mathbf{T}'_\text{IB} = \mathbf{T}_\text{IB}\mathbf{W}_\text{proj}^\top$, $\mathbf{T}'_\text{OB} = \mathbf{T}_\text{OB}\mathbf{W}_\text{proj}^\top$. Two separate gate networks are used because IB and OoB scenes are visually disjoint and a single shared gate would introduce conflicting gradient signals. Per-frame soft attention weights over the prompt banks are conditioned on the visual feature; the joint representation concatenates the visual and both fused text embeddings:
\begin{gather}
\mathbf{w}^\text{IB}_t = \mathrm{softmax}(\mathbf{W}_\text{IB}\mathbf{F}_{\text{img},t}), \quad
\mathbf{F}^\text{w}_{\text{IB},t} = \mathbf{w}^\text{IB}_t \cdot \mathbf{T}'_\text{IB}, \notag \\
\mathbf{F}^{(T+I)}_{\text{concat},t} = [\mathbf{F}_{\text{img},t} \;\|\; \mathbf{F}^\text{w}_{\text{IB},t} \;\|\; \mathbf{F}^\text{w}_{\text{OB},t}] \in \mathbb{R}^{2304},
\end{gather}
and symmetrically for $\mathbf{W}_\text{OB}\!\in\!\mathbb{R}^{8\times768}$, preserving visual information while enriching it with adaptive semantic context from both classes.

\subsection{Alignment Loss}

An alignment auxiliary loss minimises cosine distance between fused text embeddings and visual features ($\mathbf{F}_{\text{img},t}$ detached, updating only $\mathbf{W}_\text{proj}$ and gate networks), class-averaged to equalise gradient contributions from both classes:
\begin{equation}
\mathcal{L}_\text{align} = \frac{1}{2}\!\left[
  \frac{1}{|\mathcal{B}_0|}\!\sum_{t:\,y_t=0}\!\!\big(1-\cos(\mathbf{F}^\text{w}_{\text{IB},t},\mathbf{F}_{\text{img},t})\big)
  + \frac{1}{|\mathcal{B}_1|}\!\sum_{t:\,y_t=1}\!\!\big(1-\cos(\mathbf{F}^\text{w}_{\text{OB},t},\mathbf{F}_{\text{img},t})\big)
\right].
\end{equation}
Total loss: $\mathcal{L} = \mathcal{L}_\text{focal} + \lambda \mathcal{L}_\text{align}$, $\lambda=0.5$, focal $\gamma=2$.

\subsection{Temporal Modelling with Stateful LSTM}

Per-frame representations are projected and processed by a 2-layer LSTM:
\begin{gather}
\mathbf{e}_t = \mathrm{GELU}(\mathrm{Linear}_{2304\to512}(\mathrm{LayerNorm}(\mathbf{F}^{(T+I)}_{\text{concat},t}))), \notag \\
\hat{y}_t = \mathrm{Linear}(\mathrm{LSTM}(\mathbf{e}_t,\mathbf{s}_{t-1})).
\end{gather}
Hidden state $\mathbf{s}_t$ is carried across windows within a video, reset at video boundaries; overlapping windows (stride~32) increase gradient updates during training (truncated BPTT).

\subsection{Training Procedure}
\label{sec:training}

We train in two stages to separate per-frame text-visual alignment (Stage~1) from sequence-level temporal modelling (Stage~2), avoiding LSTM gradient interference with the projection layer before convergence. \textbf{Stage~1}: GatedTextFusion MLP, \texttt{layer4} partially unfrozen ($\text{lr}=10^{-3}$, $\text{lr}_\text{bb}=10^{-4}$, 15~epochs). \textbf{Stage~2}: LSTM head warm-started, backbone frozen ($\text{lr}=10^{-3}$, 15~epochs). Post-processing: majority-vote filter ($w\!=\!25$) and short-segment suppression ($<$10~frames), applied to all models.

\subsection{Semi-Supervised Extension}
\label{sec:semisup}

We extend to unlabeled data via LSTM self-training: the supervised model generates confidence-filtered pseudo-labels on unannotated videos and fine-tunes on the combined pool. Concretely, the supervised model runs in inference mode, producing a video-level confidence score $\bar{c}_v = \frac{1}{T_v}\sum_{t=1}^{T_v} \max(p_t,1-p_t)$, where $p_t$ is the OoB probability at frame~$t$. We select the $K\!=\!15$ videos with highest $\bar{c}_v$ and fine-tune for 3~epochs on the combined pool of 5~labeled and 15~pseudo-labeled videos ($\text{lr}\!=\!2\!\times\!10^{-4}$, $\lambda\!=\!0.2$, backbone frozen).

\section{Experiments}

\subsection{Dataset}

We use a proprietary dataset of robotic minimally invasive surgical procedures (da~Vinci system) spanning \textbf{12 procedure types}: inguinal hernia repair, radical prostatectomy, gynaecological procedures, fundoplication, radical cystectomy, partial nephrectomy, and others. The dataset comprises 17 fully annotated videos split into \textbf{5~training videos} ($\approx$\,7h\,32\,min) and \textbf{12~held-out test videos} ($\approx$\,16h\,54\,min), giving $\approx$\,\textbf{24h\,26\,min} of annotated footage.

\paragraph{Ethics and annotation.}
Recordings were collected under an institutional data-use agreement with written informed consent, approved under institutional ethics review (approval number 2025-R004-33). A single annotator marked OoB segment start/end timestamps in one pass (15 to 20 min per video), requiring no per-frame labelling; frame-level labels are derived by converting timestamps to frame indices. This protocol is practical for institutions with limited annotation resources. All models are evaluated against the same timestamp-derived labels.

\subsection{Models and Baselines}

\textbf{OoBNet}~\cite{lavanchy2023}: MobileNetV2 + stateful LSTM (17.0M); no language guidance. Evaluated zero-shot and supervised.

\noindent\textbf{IODA}~\cite{schulze2023}: AlexNet + stateless LSTM on 32-frame windows (40.7M); no language supervision. Evaluated zero-shot and supervised. Neither IODA nor OoBNet was originally developed or validated on robotic surgical video: IODA was trained exclusively on laparoscopic procedures, and OoBNet was not validated on da~Vinci robotic surgery.

Four ablations: \textbf{Visual-Only MLP} (SurgVLP$\to$MLP; no text), \textbf{GatedTextFusion MLP} (gated fusion + MLP; no LSTM), \textbf{Visual-Only LSTM} (SurgVLP$\to$LSTM; no text), \textbf{GatedTextFusion LSTM} (full model; proposed). Our model has 31.1M inference-active parameters (ResNet-50 + task head; the BioClinicalBERT text encoder runs once offline to encode the 21 prompts and is not called at inference), 24\% fewer than IODA's 40.7M, despite outperforming it on every metric.

\subsection{Training Details}

All SurgVLP-based models share an optimiser (AdamW, weight decay $10^{-4}$), loss (focal $\gamma=2$, to address the 9:1 IB/OoB class imbalance), and schedule (cosine annealing, 15~epochs). All videos are pre-extracted at 5 fps for all models. GatedTextFusion variants use $K_\text{IB}=13$, $K_\text{OB}=8$ prompts with $\lambda=0.5$ alignment weight. LSTM models use hidden dimension 512, 2~layers, truncated BPTT ($L\!=\!64$, stride~32). GatedTextFusion-LSTM uses two-stage training (\S\ref{sec:training}); all others use single-stage with $\text{lr}=10^{-3}$. Training is on a single NVIDIA Tesla V100 GPU. Baselines re-implemented in PyTorch. \textit{OoBNet}: TensorFlow inference-only release; training re-implemented in PyTorch from scratch per paper; 15~epochs without early stopping. \textit{IODA}: focal loss ($\gamma\!=\!2$) replaces original unweighted loss to address 9:1 IB/OoB imbalance; pretrained weights loaded with \texttt{strict=False} for zero-shot. Post-processing (majority-vote $w\!=\!25$, min-segment 10) applied to all models. All other hyperparameters match respective papers exactly.

\paragraph{Evaluation protocol.}
All models use their last-epoch checkpoint. We report F1\textsubscript{raw}, F1\textsubscript{smooth} (majority-vote smoothing, $w\!=\!25$, min-segment 10), AP (threshold-free, post-processing-independent), MCC, Jaccard, and total FP/FN segment counts across the 12 test videos (defined in Table~\ref{tab:main} footnote). All threshold-dependent metrics are computed at $\tau\!=\!0.5$.

\section{Results}

\subsection{Main Results}

{\sloppy
Table~\ref{tab:main} reports all models, all trained on the same 5 labelled videos and evaluated on the same 12-video test set. GatedTextFusion-LSTM achieves F1\textsubscript{smooth}\,=\,0.9849, outperforming IODA supervised (F1$_\text{smooth}$\,=\,0.9663) and OoBNet (F1$_\text{smooth}$\,=\,0.9390). Both baselines drop in zero-shot transfer, confirming a domain gap between laparoscopic and robotic video. AP is threshold-free and unaffected by smoothing asymmetry: our AP\,=\,0.9956 exceeds IODA supervised (0.9883) by $+0.0073$ and OoBNet supervised (0.9572) by $+0.0384$. Semi-supervised self-training further improves AP to 0.9964. Ablations confirm synergy: LSTM alone (AP\,=\,0.9868) and text fusion alone (AP\,=\,0.9923) each underperform the full combination. The FP/FN columns reveal segment-level failure modes: IODA zero-shot achieves few false positives (FP\,=\,4) but a high false negative count (FN\,=\,14); GatedTextFusion-LSTM achieves the best supervised balance (FP\,=\,19, FN\,=\,1) across the 12 test videos. This single FN occurs at a transition frame, not inside a real out-of-body segment, so no sensitive content is left unredacted. Performance remained consistent across Full-HD and SD-PAL acquisition settings.
\par}
\begin{table}[t]
\caption{Comparison on 12 held-out robotic procedures. AP is threshold-free and post-processing-independent. FP/FN: total segment counts across the 12 test videos (post-smoothing). $^\dagger$Pretrained laparoscopic weights, no robotic fine-tuning. $^\ddagger$Original TF weights, no robotic fine-tuning.}
\label{tab:main}
\centering
\small
\setlength{\tabcolsep}{3pt}
\begin{tabular}{@{}lcccccrr@{}}
\toprule
Model & F1\textsubscript{raw}\,$\uparrow$ & F1\textsubscript{smooth}\,$\uparrow$ & AP\,$\uparrow$ & MCC\,$\uparrow$ & Jac\,$\uparrow$ & FP\,$\downarrow$ & FN\,$\downarrow$ \\
\midrule
OoBNet~\cite{lavanchy2023} (zero-shot)$^\ddagger$  & 0.8545 & 0.8671 & 0.9282 & 0.8517 & 0.7821 &  114 & 10 \\
OoBNet~\cite{lavanchy2023} (supervised)            & 0.9317 & 0.9390 & 0.9572 & 0.9247 & 0.8883 &  43 & 1 \\
IODA~\cite{schulze2023} (zero-shot)$^\dagger$      & 0.8427 & 0.8436 & 0.9767 & 0.8336 & 0.7516 &  4 & 14 \\
IODA~\cite{schulze2023} (supervised)               & 0.9601 & 0.9663 & 0.9883 & 0.9603 & 0.9367 &  8 & 6 \\
\midrule
Visual-Only MLP                         & 0.9685 & 0.9796 & 0.9902 & 0.9744 & 0.9607 &  41 & 2 \\
Visual-Only LSTM                        & 0.9691 & 0.9808 & 0.9868 & 0.9762 & 0.9629 &  35 & 2 \\
GatedTextFusion MLP                     & 0.9694 & 0.9791 & 0.9923 & 0.9738 & 0.9598 &  46 & 1 \\
\textbf{GatedTextFusion LSTM}           & 0.9742 & \textbf{0.9849} & 0.9956 & \textbf{0.9809} & \textbf{0.9704} &  19 & 1 \\
\quad$+$ semi-sup.                      & \textbf{0.9793} & 0.9840 & \textbf{0.9964} & 0.9800 & 0.9688 &  18 & 1 \\
\midrule
\multicolumn{8}{@{}p{0.98\linewidth}}{\scriptsize
  F1\textsubscript{raw}: no post-processing. F1\textsubscript{smooth}: majority-vote ($w\!=\!25$, min-seg 10). AP is threshold-free and post-processing-independent; primary comparison metric. All threshold-dependent metrics were computed at $\tau\!=\!0.5$. FP: total spurious OoB segments across the 12 test videos (data loss). FN: total missed OoB segments across the 12 test videos (privacy risk). Both computed post-smoothing. Smoothing is integral to SurgAnon but not to baseline design.} \\
\bottomrule
\end{tabular}
\end{table}

\subsection{Qualitative Analysis}

\begin{figure}[!htb]
\centering
\begin{minipage}[t]{0.24\textwidth}
  \centering
  \includegraphics[width=\textwidth,height=2.6cm,keepaspectratio=false]{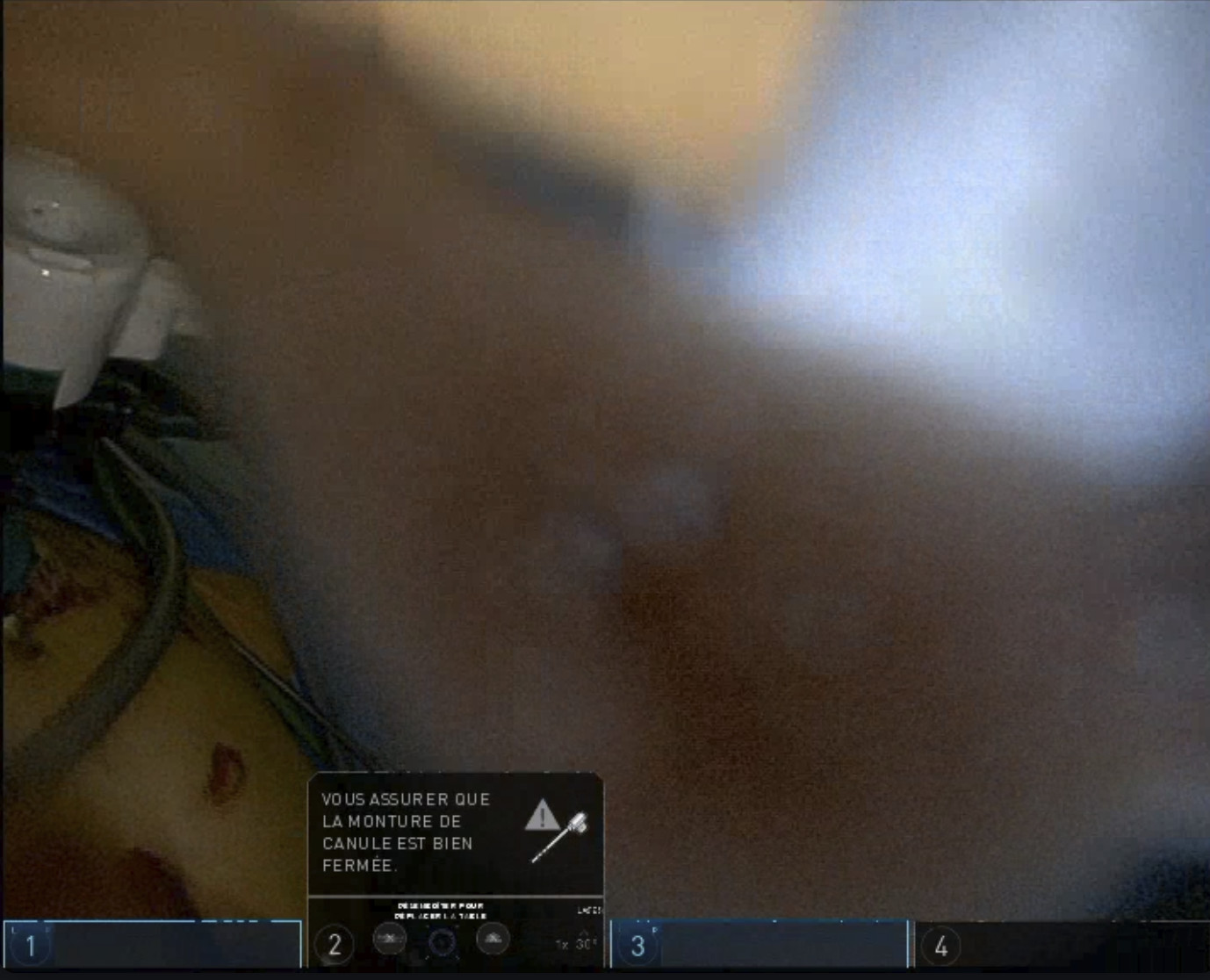}\\
  \small(a) TP
\end{minipage}
\hfill
\begin{minipage}[t]{0.24\textwidth}
  \centering
  \includegraphics[width=\textwidth,height=2.6cm,keepaspectratio=false]{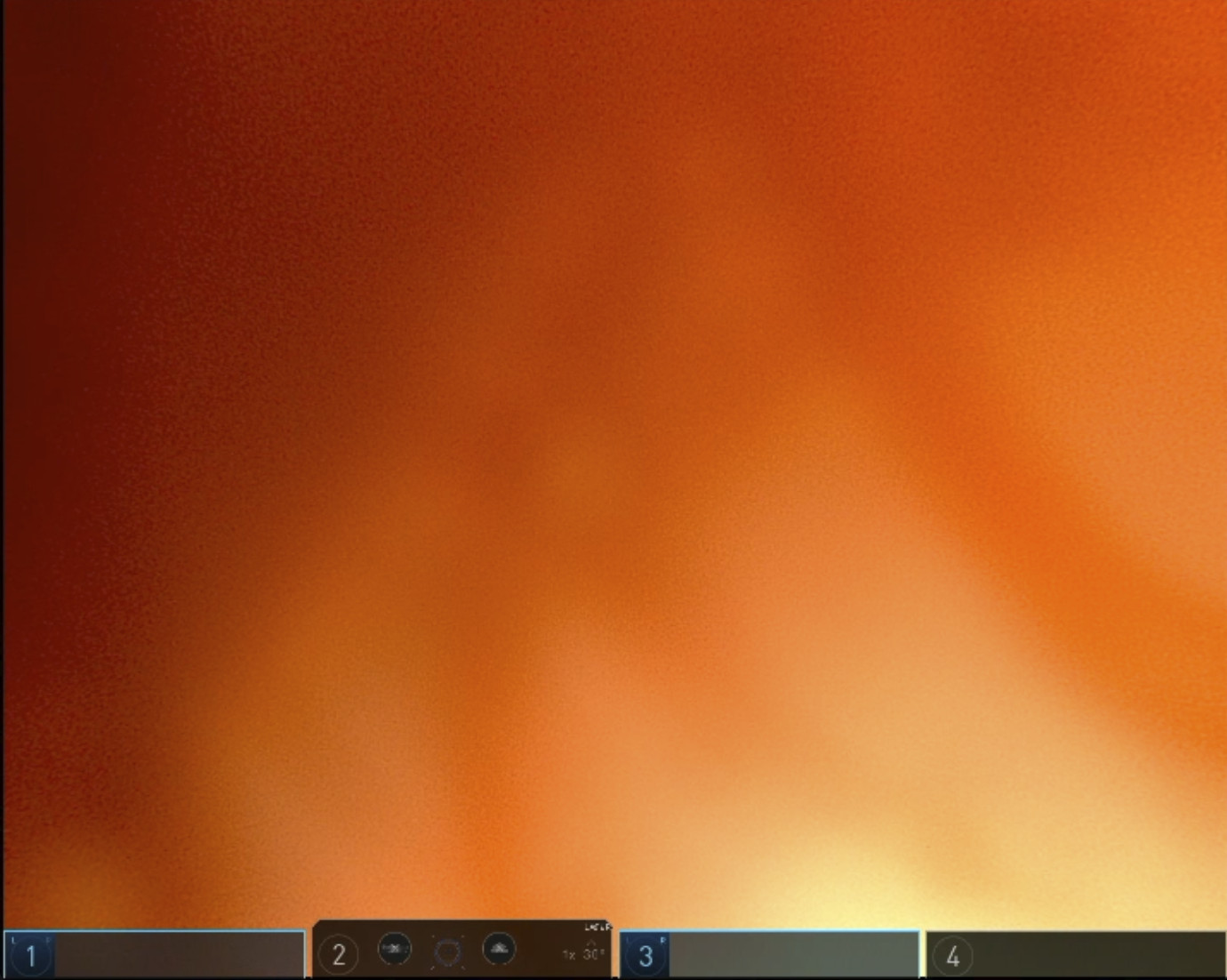}\\
  \small(b) FP
\end{minipage}
\hfill
\begin{minipage}[t]{0.24\textwidth}
  \centering
  \includegraphics[width=\textwidth,height=2.6cm,keepaspectratio=false]{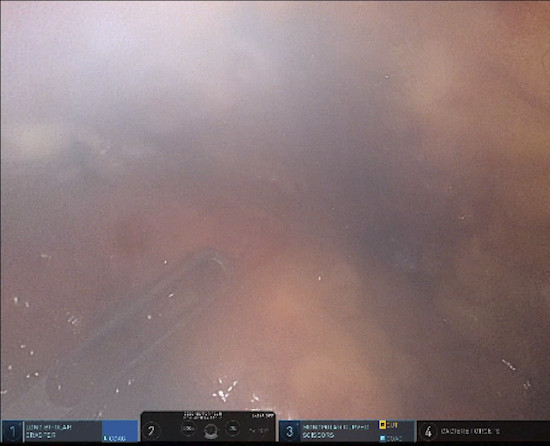}\\
  \small(c) TN
\end{minipage}
\hfill
\begin{minipage}[t]{0.24\textwidth}
  \centering
  \includegraphics[width=\textwidth,height=2.6cm,keepaspectratio=false]{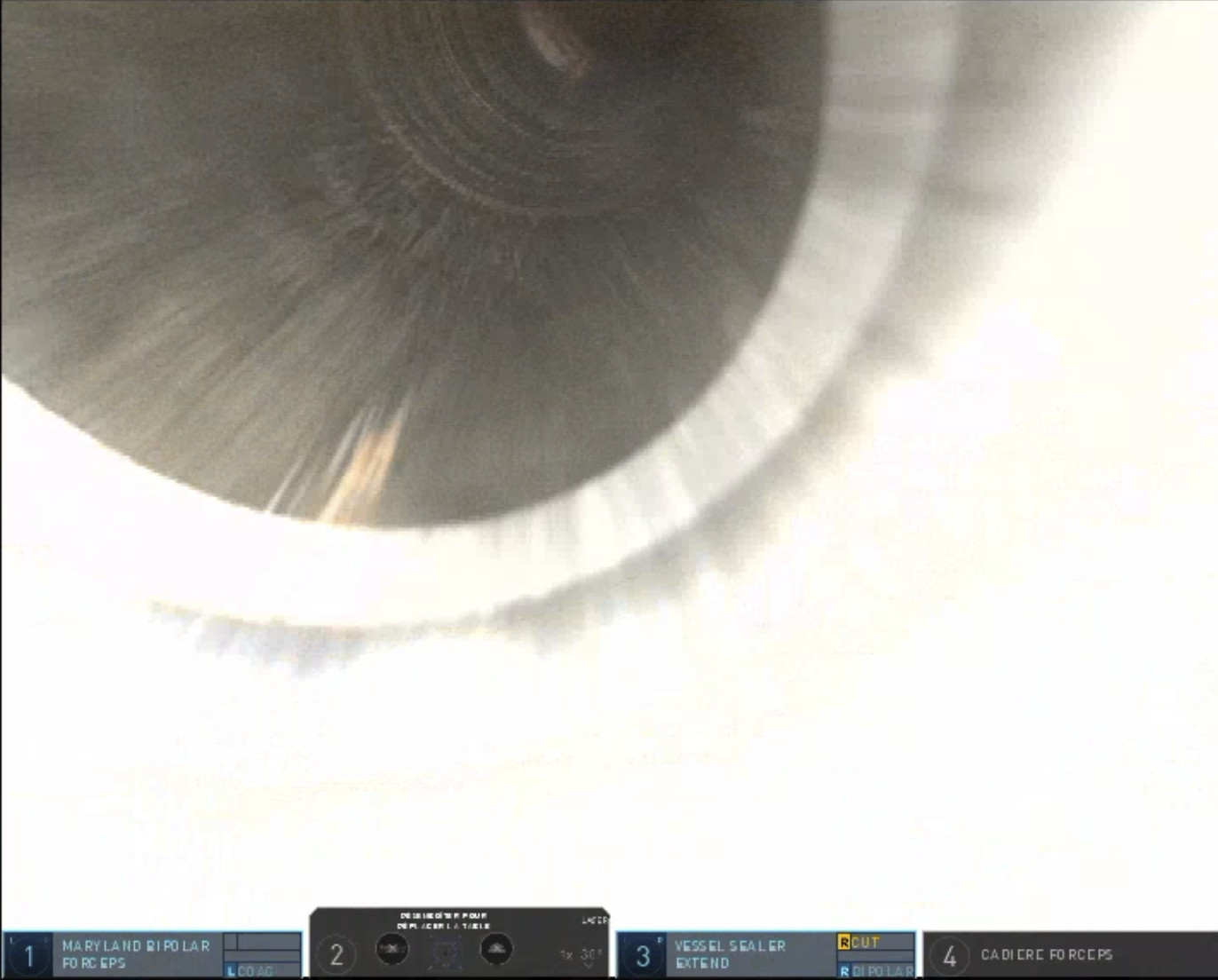}\\
  \small(d) FN
\end{minipage}
\caption{Qualitative comparison between \textbf{Ours} and the baselines (OoBNet, IODA), relative to \textbf{Ours}: (a) is a True Positive, (b) is a False Positive, (c) is a True Negative, and (d) is a False Negative.}
\label{fig:qualitative_matrix}
\end{figure}

Fig.~\ref{fig:qualitative_matrix} contrasts our model against the baselines (OoBNet, IODA), with the ground-truth class and which method is correct varying across panels. These are illustrative examples, not an exhaustive account of every error. (a)~Out-of-body OR view: \textbf{Ours} correct, both baselines misclassify as in-body. (b)~In-body, heavily blurred near-field occlusion: both baselines correct, \textbf{Ours} produces a false positive. (c)~In-body frame with electrocautery smoke: \textbf{Ours} correct, both baselines misclassify as OoB. (d)~Out-of-body trocar-valve transition frame: a baseline is correct, \textbf{Ours} misclassifies as in-body, and it occurs at a transition frame, not inside a real out-of-body scene.

\section{Discussion and Analysis}
\paragraph{Where baselines fail and why language helps.}
Purely visual methods struggle where surface appearance is ambiguous or shifts across domains; our learned gates leverage semantic language cues to resolve these cases and consistently outperform the baselines. The frozen SurgVLP backbone (AP\,=\,0.9902) surpasses IODA supervised (AP\,=\,0.9883) with only 5.99M trainable task-head parameters vs.\ IODA's 40.7M total; gated fusion adds $+0.0021$~AP and, with LSTM, yields a 4.8$\times$ larger F1 gain, confirming temporal modelling and language guidance are synergistic. Gate weights averaged across training frames suggest coherent selection: IB by grasping/cutting (0.260) and vessel clipping (0.255); OoB by trocar insertion (0.308) and face visibility (0.255); cross-class similarity drops to $-0.88$. Despite training on only five procedures, performance remained strong across twelve held-out procedure types, suggesting that the learned representation generalises across diverse robotic surgeries within our dataset, though limited to one institution and platform. The F1 drop (0.9849\,$\to$\,0.9840) in semi-supervised training reflects noisier pseudo-label boundaries, while AP improves (0.9956\,$\to$\,0.9964). GatedTextFusion-LSTM has just 1 missed OoB segment across the 12 test videos, and it occurs at a transition frame, not inside a real out-of-body scene.
\section{Conclusion}
\noindent GatedTextFusion-LSTM achieves F1$_\text{smooth}$\,=\,0.9849 and AP\,=\,0.9956 on 17 da~Vinci procedures, outperforming OoBNet and IODA with 24\% fewer parameters compared to IODA. It yields only 1 missed OoB segment across the 12 test videos, and this residual false negative occurs at a trocar transition rather than within an out-of-body scene, consistent with OoB gate weights prioritising face visibility (0.255); semi-supervised self-training further pushes AP to 0.9964. Due to patient privacy, the underlying video dataset cannot be released, consistent with the field norm followed by OoBNet and IODA. Code and trained model weights are available at \url{https://github.com/suyashkumar234/SurgAnon}.

\subsubsection{Acknowledgments.}
\noindent This work was supported by the 3IA C\^ote d'Azur Investments under Grant ANR-23-IACL-0001.

\subsubsection{Disclosure of Interests.}
\noindent The authors declare no competing interests.

\bibliographystyle{splncs04}

\end{document}